\documentclass[letterpaper]{article} % DO NOT CHANGE THIS
\usepackage{aaai2027}  % DO NOT CHANGE THIS
\usepackage[hyphens]{url}  % DO NOT CHANGE THIS
\usepackage{graphicx} % DO NOT CHANGE THIS
\usepackage{natbib}  % DO NOT CHANGE THIS AND DO NOT ADD ANY OPTIONS TO IT
\usepackage{caption} % DO NOT CHANGE THIS AND DO NOT ADD ANY OPTIONS TO IT
\usepackage{algorithm}
\usepackage{algorithmic}

\usepackage{newfloat}
\usepackage{listings}
\DeclareCaptionStyle{ruled}{labelfont=normalfont,labelsep=colon,strut=off} % DO NOT CHANGE THIS
\floatstyle{ruled}
\newfloat{listing}{tb}{lst}{}
\floatname{listing}{Listing}

\usepackage{booktabs}

\usepackage{algorithm}
\usepackage{algorithmic}
\usepackage{pifont}
\usepackage{amsmath, amssymb}

\usepackage{multirow}
\usepackage{booktabs}
\usepackage{colortbl}
\usepackage{xcolor}
\usepackage{url}            % simple URL typesetting

\definecolor{colorfirst}{rgb}{0.76, 0.87, 0.92}
\definecolor{colorsecond}{rgb}{.866,.945, 0.831}
\definecolor{colorthird}{rgb}{1, 0.98, 0.83}
\definecolor{colorcite}{rgb}{0.212, 0.490, 0.741}

\title{MVSPro: Multi-View Stereo with Probability Volume Diffusion}
\author{
    Rui Yang\equalcontrib,
    Jianfei Jiang\equalcontrib,
    Qiankun Liu\corresponding,
    Huimin Ma\corresponding
}
\affiliations{
    University of Science and Technology Beijing, China \\
    ruiyang@xs.ustb.edu.cn, jiangjf@xs.ustb.edu.cn,
    liuqk3@ustb.edu.cn, mhmpub@ustb.edu.cn
}

\begin{document}

\maketitle

\begin{abstract}
Existing learning-based Multi-View Stereo (MVS) methods typically rely on cost volume regularization to suppress matching noise. However, conventional CNN-based regularization is constrained by local receptive field, whereas Transformer-based regularization introduces substantial computational overhead. To address these limitations, we propose MVSPro, an MVS framework with Probability Volume Diffusion (PVD) that performs condition-guided reverse diffusion directly on the compact probability volume. The merits of our method lie in three aspects: (1) The probability volume is much more compact than the cost volume, which naturally introduces less computational cost; (2) A Depth Attention Module (DAM) and a Spatial Attention Module (SAM) decouple context modeling along the depth and spatial dimensions, respectively; and (3) PVD serves as a lightweight plug-in for existing coarse-to-fine MVS methods and consistently improves their performance. Extensive experiments on the DTU dataset and the Tanks-and-Temples benchmark show that MVSPro outperforms existing state-of-the-art methods without monocular vision foundation models while maintaining a superior balance between performance and efficiency.
\begin{links}
    \link{Code}{https://github.com/RuiYang26/MVSPro}
\end{links}

\end{abstract}

\section{Introduction}

Multi-View Stereo (MVS) is a fundamental task in 3D computer vision that aims to reconstruct dense 3D geometry from calibrated multi-view images and has various applications~\cite{unposed-to-3d, xyzcylinder,guo2026qal3d}. Traditional MVS methods~\cite{gipuma, acmmp} often rely on hand-crafted matching criteria and photometric consistency, which become unreliable in textureless or reflective regions.

Learning-based MVS methods~\cite{mvsnet, rmvsnet} employ neural networks to extract multi-view image features and learn a cost volume regularization for depth estimation. More recently, coarse-to-fine methods~\cite{casmvsnet, unimvsnet, dmvsnet} have become the dominant paradigm because their multi-stage architectures progressively narrow the depth range and refine depth predictions. However, these methods commonly employ 3D CNN U-Nets for cost volume regularization, whose finite receptive fields limit the ability to capture sufficient long-range context for resolving ambiguous correspondences. Such ambiguities can propagate to the probability volume and produce inaccurate probability distributions, ultimately leading to erroneous depth predictions. As illustrated in Fig.~\ref{fig:visualization}, conventional 3D CNN U-Net regularization assigns insufficient probability to the depth hypotheses closest to the ground-truth depth, resulting in inaccurate depth maps.

\begin{figure}[!t]
  \centering
  \includegraphics[width=\linewidth]{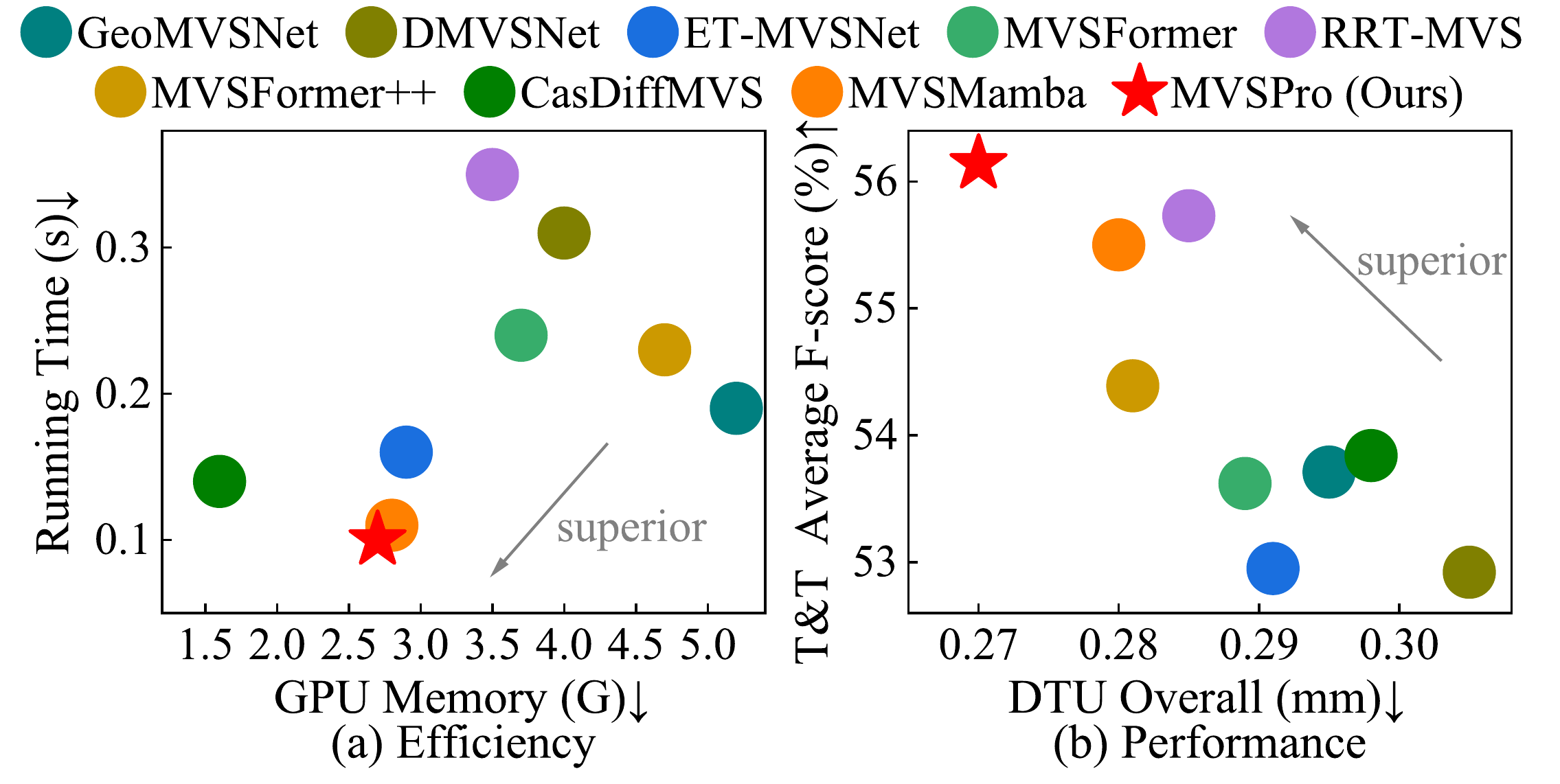}
  \caption{Comparison with SOTA coarse-to-fine MVS methods in terms of efficiency and performance. (a) Running time and GPU memory consumption at a resolution of 832$\times$1152 with 5-view images on DTU. (b) The Overall error on DTU and the average F-score on T\&T benchmark.}
  \label{fig:figure1}
  % \vspace{-2mm}
\end{figure}

To capture global context beyond the limited receptive fields of 3D CNN U-Nets, several methods have introduced window-based attention~\cite{wtmvsnet, costformer}, sequence-based vanilla attention~\cite{mvsformer++}, and depth-wise slice attention~\cite{jiang2025rrt} for cost volume regularization. However, applying attention directly to high-dimensional cost volumes incurs substantial computational overhead.

Diffusion models learn to recover target data from Gaussian noise through a reverse denoising process~\cite{ddpm, score, generative}. Conditional diffusion models further incorporate task-specific conditions to guide this process toward accurate predictions~\cite{dhariwal2021diffusion, rombach2022high, ji2023ddp}. CasDiffMVS~\cite{diffmvs} introduces conditional diffusion into MVS by modeling the residual between an initial depth estimate and the ground-truth depth, and directly reconstructs the clean residual through a single DDIM sampling step during inference. However, its diffusion process operates on a single depth map regressed from the probability volume, after the distributional information over alternative depth hypotheses has already been discarded.

To address these limitations, we propose MVSPro, a novel MVS framework equipped with Probability Volume Diffusion (PVD). To efficiently model global context while preserving the distributional information across depth hypotheses, PVD performs conditional diffusion directly on the compact probability volume before depth prediction. During training, we construct a ground-truth probability volume as the clean target and use the initial probability volume, estimated depth map, and confidence map as conditional inputs. This design allows PVD to be integrated directly into existing coarse-to-fine MVS methods as a plug-and-play module. The Depth Attention Module (DAM) captures dependencies across depth hypotheses and facilitates the injection of conditional information, whereas the Spatial Attention Module (SAM) employs window-based attention to model long-range spatial dependencies during denoising. As shown in Fig.~\ref{fig:figure1}(b), MVSPro achieves state-of-the-art performance on the DTU~\cite{dtu} and T\&T~\cite{tanks} benchmarks, while Fig.~\ref{fig:figure1}(a) demonstrates competitive efficiency in terms of running time and GPU memory consumption. Collectively, these results show that MVSPro achieves a favorable balance between performance and efficiency. The strong reconstruction performance is further supported by Fig.~\ref{fig:visualization}, where PVD assigns higher probabilities to the depth hypotheses closest to the ground-truth depth, thereby enabling more accurate depth prediction.

In summary, our main contributions are as follows:

\begin{itemize}
    \item We propose a lightweight and plug-and-play Probability Volume Diffusion (PVD), which introduces condition-guided reverse diffusion on the compact probability volume to recover reliable probability distributions.
    \item We introduce a Depth Attention Module (DAM) and a Spatial Attention Module (SAM) to decouple global-context modeling along the depth and spatial dimensions, respectively.
    \item Extensive experiments demonstrate that MVSPro achieves state-of-the-art performance on both the DTU dataset and the Tanks-and-Temples benchmark among methods without monocular vision foundation models, while maintaining a favorable balance between performance and efficiency.
\end{itemize}

\section{Related Work}

\begin{figure}[t]
  \centering
  \includegraphics[width=\linewidth]{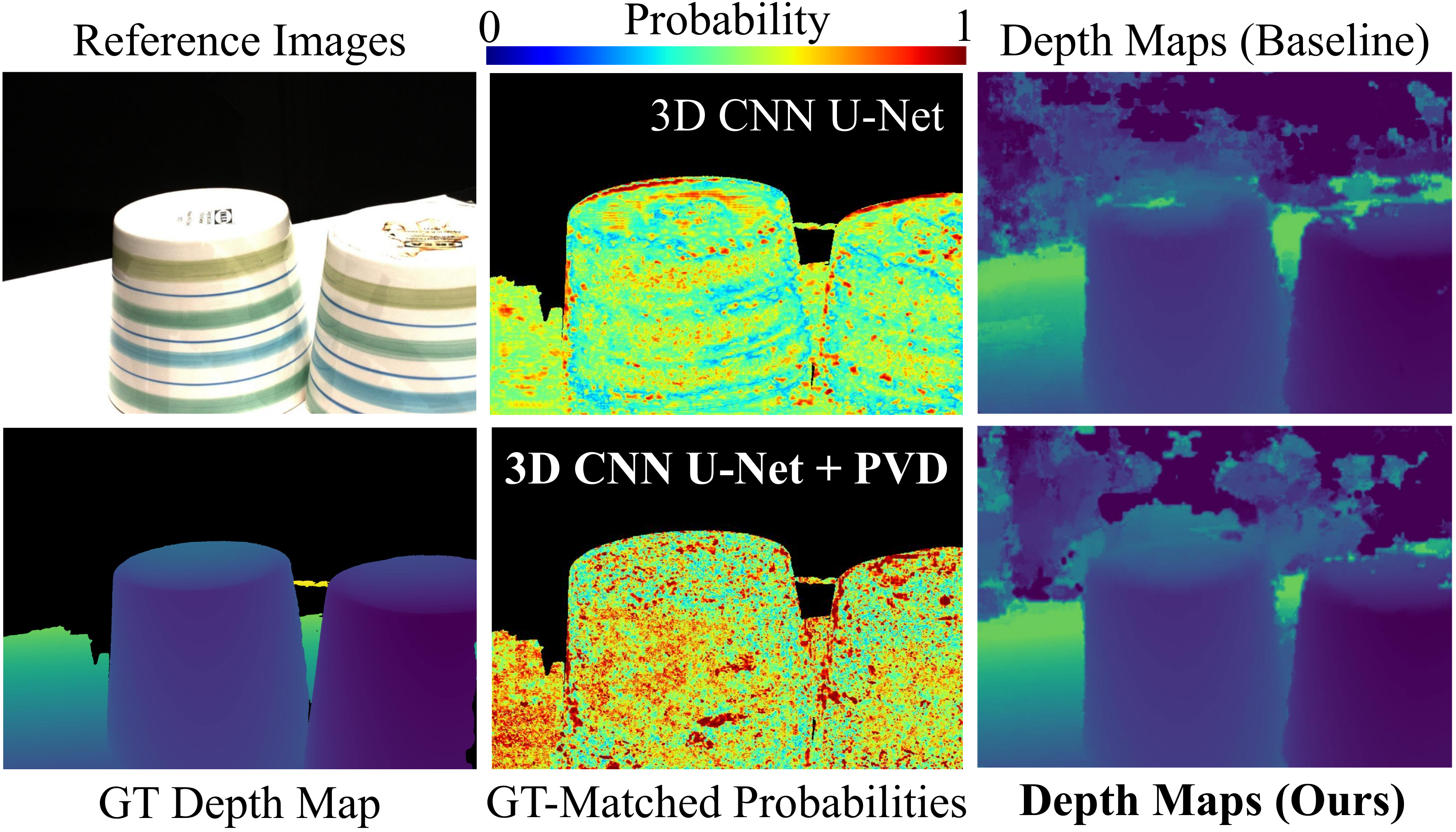}
  \caption{Visualization comparison of 3D CNN U-Net without and with our proposed PVD. The middle column visualizes, at each pixel, the probability value in the probability volume corresponding to the depth hypothesis closest to the GT depth maps. PVD predicts more accurate depth maps.}
  \label{fig:visualization}
  % \vspace{-2mm}
\end{figure}

\subsection{Learning-based Multi-View Stereo}

Learning-based MVS methods estimate dense scene geometry from calibrated multi-view images. MVSNet~\cite{mvsnet} introduced an end-to-end framework that extracts image features, constructs and regularizes a cost volume, and predicts depth maps. Following this pipeline, RNN-based approaches~\cite{rmvsnet, aarmvsnet} reduce memory consumption by sequentially processing depth planes, but sacrifice inference speed. Iterative update-based methods~\cite{patchmatchnet, effimvs, itermvs, dimvs, dimvs++, diffmvs} efficiently refine depth estimates, yet often exhibit limited reconstruction accuracy. Coarse-to-fine methods~\cite{casmvsnet, unimvsnet, dmvsnet} progressively refine depth predictions across multiple scales and provide a favorable trade-off between reconstruction performance and computational efficiency. However, early coarse-to-fine methods commonly employ 3D CNN U-Nets for cost volume regularization, whose finite receptive fields limit long-range context modeling in challenging regions.

\subsection{Cost Volume Regularization in MVS}
To resolve matching ambiguities beyond the limited receptive fields of 3D CNNs, recent MVS methods adopt Transformer-based cost volume regularization. WT-MVSNet~\cite{wtmvsnet} and CostFormer~\cite{costformer} use window-based attention~\cite{windowattention} along the depth and spatial dimensions, whereas MVSFormer++~\cite{mvsformer++} employs vanilla attention for global interaction over flattened cost volumes. RRT-MVS~\cite{jiang2025rrt} applies Swin Transformers~\cite{windowattention} to depth-wise cost volume slices. However, attention on high-dimensional cost volumes remains computationally expensive. Recent MVS methods~\cite{monomvsnet,bridge,ecmvsnet,spe-mvs} leverage monocular priors to alleviate matching ambiguities but rely on vision foundation models (VFMs) pretrained on large-scale datasets~\cite{dav2,pda}. To achieve high reconstruction performance while preserving efficiency, PVD performs condition-guided diffusion on the compact probability volume without additional pretrained priors.

\begin{figure*}[!t]
  \centering
  \includegraphics[width=\textwidth]{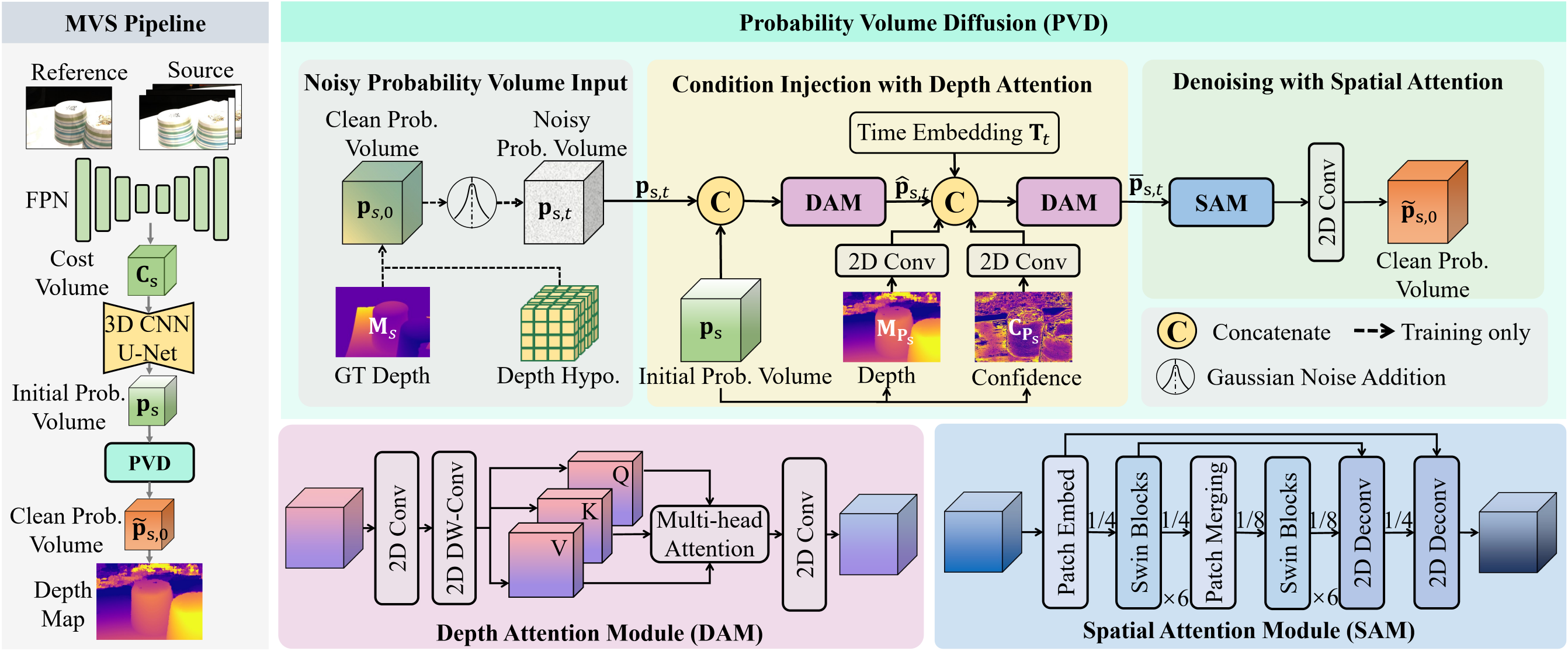}
  \caption{Overview architecture of MVSPro. We apply the proposed Probability Volume Diffusion (PVD) after the initial probability volume in a standard coarse-to-fine MVS pipeline. First, a noisy probability volume is constructed based on GT depth. Next, conditional information is injected through the Depth Attention Module (DAM). Finally, the Spatial Attention Module (SAM) performs denoising to produce a clean probability volume.}
  \label{fig:overview}
\end{figure*}

\subsection{Diffusion Model}
% Diffusion models learn a reverse process that recovers clean data from Gaussian-corrupted states~\cite{ddpm, score, generative}. Some methods predict the injected noise $\boldsymbol{\epsilon}$ or velocity $\mathbf{v}$~\cite{ddpm, ho2022video}, whereas JiT~\cite{jit} demonstrates the effectiveness of directly predicting the clean sample $\mathbf{x}_0$ in high-dimensional spaces. For discriminative perception tasks, conditional diffusion incorporates task-specific states during denoising to constrain the solution space and produce accurate deterministic predictions~\cite{dhariwal2021diffusion, rombach2022high, ji2023ddp}. CasDiffMVS~\cite{diffmvs} uses the residual between an initial depth estimate and the ground-truth depth as the diffusion target. DiffuVolume~\cite{diffuvolume} introduces diffusion into stereo matching by using a diffusion volume as an attention-like filter for the cost volume and iteratively updating it through multiple denoising steps. In contrast, PVD applies conditional diffusion directly to the probability volume and predicts its clean form, thereby preserving the probability distribution across depth hypotheses.

Diffusion models recover clean data from Gaussian noise through a learned reverse process~\cite{ddpm,score,generative}. Some methods predict noise $\boldsymbol{\epsilon}$ or velocity $\mathbf{v}$~\cite{ddpm,ho2022video}, while JiT~\cite{jit} shows that directly predicting the clean sample $\mathbf{x}_0$ is effective in high-dimensional spaces. For discriminative tasks, conditional diffusion uses task-specific information to constrain denoising~\cite{dhariwal2021diffusion,rombach2022high,ji2023ddp}. CasDiffMVS~\cite{diffmvs} uses the residual between an initial depth estimate and ground-truth depth as the diffusion target. DiffuVolume~\cite{diffuvolume} iteratively denoises a diffusion volume that acts as an attention-like filter for the stereo cost volume. PVD applies conditional diffusion directly to the probability volume and predicts its clean form, preserving the distribution over depth hypotheses.

\section{Methodology}

\subsection{Network Overview}
The overall architecture of MVSPro is illustrated in Fig.~\ref{fig:overview}. Following the coarse-to-fine paradigm~\cite{casmvsnet,mvster}, our framework first extracts multi-view features and regularizes the cost volume using a 3D CNN U-Net to construct the initial probability volume, as detailed in the supplementary material. To resolve ambiguities in challenging regions, we introduce PVD, which performs condition-guided reverse diffusion directly on the compact probability volume before depth prediction. In the PVD, a noisy probability volume is first constructed based on the Ground-Truth (GT) depth map. Then, the conditions from the initial probability volume and time step embedding are injected with the help of depth attention. Finally, the noise in the input is denoised with the help of spatial attention. Different from the conventional diffusion model in the image generation task, which predicts the noise and is trained with a $\mathcal{L}_2$ loss function, our PVD directly predicts the clean probability volume and the MVSPro is trained with a cross-entropy loss. The diffusion acceleration strategy (e.g., DDIM) can also be used for MVSPro to maintain the efficiency.

\subsection{Noisy Probability Volume Input}
\label{sec:noisy_input}
The proposed PVD takes a noisy probability volume as input and learns to reconstruct the clean probability volume under the guidance of the initial probability volume (as well as the time embedding).

Take the $s$-th scale for example, let $\mathbf{P}_{s,0} \in \mathbb{R}^{D_s \times \frac{H}{2^{3-s}} \times \frac{W}{2^{3-s}}}$ be the clean probability volume, it is constructed based on the GT depth map $\mathbf{M}_s \in \mathbb{R}^{\frac{H}{2^{3-s}} \times \frac{W}{2^{3-s}}}$ and the sorted depth hypothesis $\{\rho_d\}_{d=0}^{D_s-1}$ inspired by~\cite{diffuvolume}. 
Specifically, a clamped depth map $\hat{\mathbf{M}}_s \in \mathbb{R}^{\frac{H}{2^{3-s}} \times \frac{W}{2^{3-s}}}$ is firstly obtained by clamping $\mathbf{M}_s$ with the minimum depth hypothesis $\rho_0$ and the maximum depth hypothesis $\rho_{D-1}$:
\begin{equation}
    \hat{\mathbf{M}}_s[h,w]= \max(\rho_0, \min(\rho_{D-1}, \mathbf{M}_s[h,w])).
\end{equation}
For each pixel $(h,w)$, let $d \in \{0,\ldots,D_s-2\}$ satisfy $\rho_d \le \hat{\mathbf{M}}_s[h,w] < \rho_{d+1}$, where $d=D_s-2$ when $\hat{\mathbf{M}}_s[h,w]=\rho_{D_s-1}$. The probability is linearly distributed between the two adjacent depth hypotheses as
\begin{equation}
\begin{aligned}
\lambda_{s,h,w}
&=
\frac{\hat{\mathbf{M}}_s[h,w]-\rho_d}
     {\rho_{d+1}-\rho_d},\\
\mathbf{P}_{s,0}[d',h,w]
&=
\begin{cases}
1-\lambda_{s,h,w}, & d'=d,\\
\lambda_{s,h,w}, & d'=d+1,\\
0, & \text{otherwise}.
\end{cases}
\end{aligned}
\label{eq:clean_probability}
\end{equation}

Note that for out-of-bounds depth values in $\hat{\mathbf{M}}_s$, the clamping operation inherently makes the corresponding boundary plane probability to be 1 (i.e., $\mathbf{P}_{s,0}[0,h,w]=1$ or $\mathbf{P}_{s,0}[D_s-1,h,w]=1$ for the clamped value $\hat{\mathbf{M}}_s[h,w]$). Since the values in $\mathbf{P}_{s,0}$ are bounded in the range of [0,1], we further normalize it to the range of [-1,1] as $\hat{\mathbf{P}}_{s,0}=2\mathbf{P}_{s,0} - 1$.

In the training stage, following the standard forward diffusion process detailed in the supplementary material, we randomly sample a timestep $t$ and generate the noisy probability volume as $\mathbf{P}_{s,t}=\sqrt{\bar{\alpha}_t}\hat{\mathbf{P}}_{s,0}+\sqrt{1-\bar{\alpha}_t}\boldsymbol{\epsilon}$, which is used as the input of PVD.

\subsection{Condition Injection with Depth Attention}
\label{sec:condition_injection}

From the construction procedure of the noisy probability volume $\mathbf{P}_{s,t}$, it can be seen that no input information is contained in $\mathbf{P}_{s,t}$, making it  impossible to enhance the probability volume for the input reference image solely on $\mathbf{P}_{s,t}$. Therefore, some conditions from the input are necessary. 

Firstly, we directly use the initial probability volume $\mathbf{P}_s$ as the condition. Specifically, we concatenate the noisy probability volume $\mathbf{P}_{s,t}$ with the initial probability volume $\mathbf{P}_s$ along the depth dimension. 
%, producing the probability volume $\hat{\mathbf{P}}{_{s,t}} \in \mathbb{R}^{2D \times \frac{H}{2^{3-s}} \times \frac{W}{2^{3-s}}}$. 
Since the depth dimension of the concatenated probability volume physically correspond to the discrete depth planes, it inherently contains essential geometric information. To fully utilize this geometric information, we design a Depth Attention Module (DAM) to explicitly mine and enhance these probability dependencies along the depth dimension. We denote the output of DAM as $\hat{\mathbf{P}}{_{s,t}} \in \mathbb{R}^{2D_s \times \frac{H}{2^{3-s}} \times \frac{W}{2^{3-s}}}$.

Given an input feature, DAM first employs a $1\times1$ point-wise convolution and a $3\times3$ depth-wise convolution layer to expand the depth dimension by a factor of three. The depth-expanded features are then chunked into query, key, and value features. 
Then the spatial dimension of query, key, and value features is flattened as the channel dimension, while the depth dimension is treated as the sequence length to perform the multi-head attention. The attended feature is reshaped back, which is further processed by a $1\times1$ point-wise convolution. 

Secondly, instead of directly conditioning on the initial probability volume $\mathbf{P}_{s}$, we further use the depth map $\mathbf{M}_{\mathbf{P}_{s}} \in \mathbb{R}^{1 \times \frac{H}{2^{3-s}} \times \frac{W}{2^{3-s}}}$ and depth confidence  $\mathbf{C}_{\mathbf{P}_{s}} \in \mathbb{R}^{1 \times \frac{H}{2^{3-s}} \times \frac{W}{2^{3-s}}}$ as the condition, which are obtained by applying the
``Winner-Takes-All" (WTA) depth selection
to the initial probability volume $\mathbf{P}_{s}$ along the depth dimension.
In detail, both of $\mathbf{M}_{\mathbf{P}_{s}}$ and $\mathbf{C}_{\mathbf{P}_{s}}$ are processed by a $3 \times 3$ convolution layer, which are denoted as $\hat{\mathbf{M}}_{\mathbf{P}_{s}} \in \mathbb{R}^{D' \times \frac{H}{2^{3-s}} \times \frac{W}{2^{3-s}}}$ and $\hat{\mathbf{C}}_{\mathbf{P}_{s}} \in \mathbb{R}^{D' \times \frac{H}{2^{3-s}} \times \frac{W}{2^{3-s}}}$, where $D'$ ($=8$ in default) is the depth dimension of these two conditions. 
Then, $\hat{\mathbf{M}}_{\mathbf{P}_{s}}$ and $\hat{\mathbf{C}}_{\mathbf{P}_{s}}$, as well as the time embedding $\mathbf{T}_t \in \mathbb{R}^{C \times \frac{H}{2^{3-s}} \times \frac{W}{2^{3-s}}}$ are concatenated with $\hat{\mathbf{P}}{_{s,t}}$ along the depth dimension, which is processed by another DAM. We denote the output of this DAM as $\bar{\mathbf{P}}{_{s,t}} \in \mathbb{R}^{(2D_s+2D'+C) \times \frac{H}{2^{3-s}} \times \frac{W}{2^{3-s}}}$.

\subsection{Denoising with Spatial Attention}
\label{sec:denoising}

While DAM effectively models depth correlations, resolving depth ambiguities in challenging regions necessitates a broader spatial context. 
To efficiently capture the spatial dependencies, we formulate the denoising procedure with a Spatial Attention Module (SAM).

The SAM is a lightweight U-shape network, which is built upon Swin blocks~\cite{windowattention}. It takes $\bar{\mathbf{P}}{_{s,t}}$ as input, and produces the enhanced probability volume. Within SAM, the depth dimension is treated as the channel dimension, while the spatial dimension is flattened as the sequence length  for the multi-head attention to capture the spatial context.

The output of SAM is further fed into a $3\times 3$ convolution layer (followed by a softmax function) to produce the denoised clean probability volume $\tilde{\mathbf{P}}_{s,0} \in \mathbb{R}^{D_s \times \frac{H}{2^{3-s}} \times \frac{W}{2^{3-s}}}$. 

\begin{figure*}[!t]
  \centering
  \includegraphics[width=\textwidth]{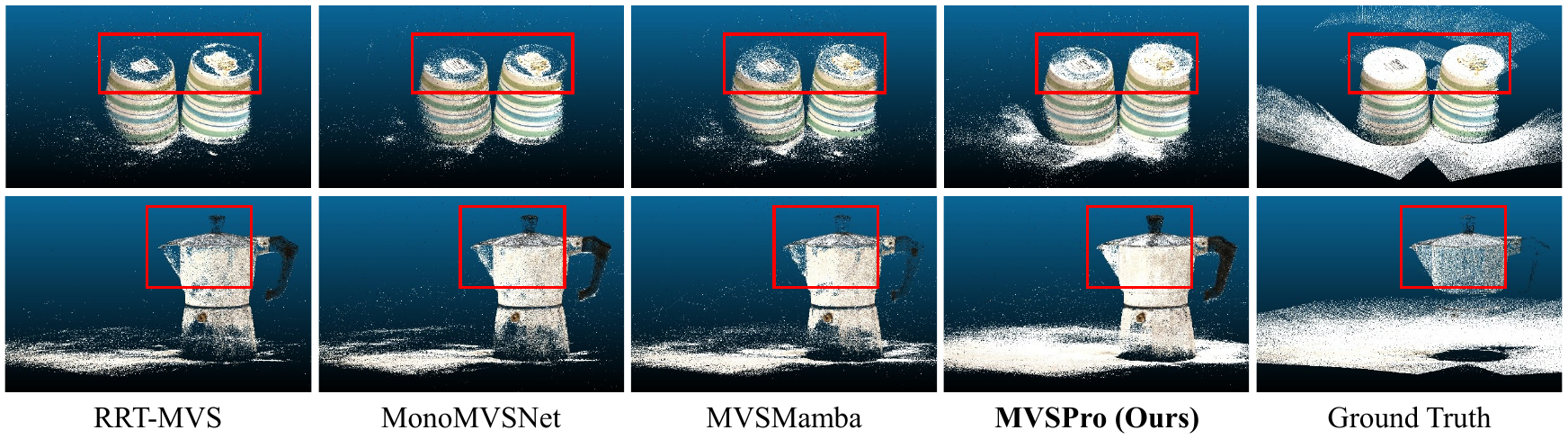}
  \caption{Qualitative comparison of point clouds on DTU with challenging scan48 and scan77. Our method achieves better reconstruction performance in challenging regions (red bounding boxes) containing weak textures and reflective surfaces.}
    \label{fig:dtu_ply}
\end{figure*}

\subsection{Training Loss}
Different from conventional diffusion models that predict the injected noise, PVD predicts the clean probability volume at the final stage. All four stages are supervised using standard cross-entropy loss. The overall loss is defined as
\begin{equation}
\mathcal{L}_{overall}
=
\sum_{s=0}^{2}
\mathcal{L}_{ce}
\left(
\mathbf{P}_{s},
\mathbf{Y}_{s}
\right)
+
\mathcal{L}_{ce}
\left(
\tilde{\mathbf{P}}_{3,0},
\mathbf{Y}_{3}
\right),
\end{equation}
where $\mathbf{Y}_{s}$ denotes the GT probability volume at the $s$-th stage. The cross-entropy loss is averaged over valid pixels.

\subsection{Diffusion Acceleration via DDIM} 
\label{sec:acceleration_with_ddim}

The standard DDPM necessitates a Markov chain sampling of $\tau$ steps, which is computationally expensive.% for high-resolution 3D cost volumes. 
To achieve inference efficiency, we exploit the DDIM skip-step sampling strategy detailed in the supplementary material.

During inference, starting from $\mathbf{P}_{s,\tau} \sim \mathcal{N}(0,\mathbf{I})$, PVD predicts the clean probability volume $\tilde{\mathbf{P}}_{s,0}$. When an intermediate DDIM update is required, the prediction is mapped to the diffusion range $[-1,1]$ as $\hat{\tilde{\mathbf{P}}}_{s,0}=2\tilde{\mathbf{P}}_{s,0}-1$, consistent with the training process. Based on the normalized prediction at step $t$, the latent probability volume at step $t-\Delta t$ is updated following the skip-step sampling strategy detailed in the supplementary material:
\begin{equation}
    \mathbf{P}_{s,t-\Delta t}
    =
    \sqrt{\bar{\alpha}_{t-\Delta t}}
    \hat{\tilde{\mathbf{P}}}_{s,0}
    +
    \sqrt{1-\bar{\alpha}_{t-\Delta t}-\sigma_t^2}
    \tilde{\boldsymbol{\epsilon}}
    +
    \sigma_t\mathbf{z}.
\end{equation}
$\mathbf{P}_{s,t-\Delta t}$ is then used as the input of PVD for the next iteration. In our default setting, we set $\Delta t=\tau$, requiring only one step to predict the clean probability volume from Gaussian noise and thereby maintaining the superior efficiency of PVD.

\section{Experiment}

\subsection{Datasets}
We utilize three standard MVS datasets. (1) DTU~\cite{dtu}: This dataset features 128 indoor scenes captured in a highly controlled laboratory environment. Each scene includes either 49 or 64 camera viewpoints across seven distinct illumination settings. Following MVSNet~\cite{mvsnet}, we divide the data into training, validation, and testing subsets, yielding 27,097 samples for training. DTU serves as a primary benchmark for both network training and quantitative evaluation. (2) Tanks-and-Temples (T\&T)~\cite{tanks}: Serving as a comprehensive real-world dataset, it encompasses 14 diverse indoor and outdoor environments. To thoroughly assess the generalization capabilities of MVS algorithms, the benchmark is categorized into an intermediate and an advanced set based on reconstruction complexity. (3) BlendedMVS: A massive synthetic dataset dedicated exclusively to network training, containing 106 scenes for training alongside 7 scenes reserved for validation.

\subsection{Implementation Details}
We implement MVSPro in PyTorch~\cite{pytorch} and optimize it using Adam~\cite{adam}. The model is trained and evaluated on DTU~\cite{dtu}. For evaluation on T\&T~\cite{tanks}, we jointly train the model on DTU and BlendedMVS~\cite{blendedmvs} using balanced sampling. The final point clouds are reconstructed using the dynamic fusion strategy~\cite{d2hcrmvsnet}. For DTU training, we use 5-view images at a resolution of $512 \times 640$ with a batch size of 4 for 15 epochs. The initial learning rate is set to 0.001 and halved at the 10-th, 12-th, and 14-th epochs. Balanced training~\cite{mvsformer++} uses 9-view images at $512 \times 640$ with a batch size of 2 under the same optimization schedule. Following prior works~\cite{mvsmamba}, we additionally train MVSPro* on high-resolution DTU images of size $1024 \times 1280$. The four coarse-to-fine stages use 32, 16, 8, and 4 inverse-depth hypotheses, with corresponding interval ratios of 2, 1, 1, and 0.5 and group-correlation dimensions of 4, 4, 4, and 4. PVD is applied to the last stage ($s=3$). For PVD, we set the total number of diffusion timesteps to $\tau=1000$ and use a linear variance schedule from $\beta_1=10^{-4}$ to $\beta_\tau=0.02$

\begin{table}[!t]
\small
\centering
\setlength{\tabcolsep}{1.5mm}
\begin{tabular}{lccccc}
\toprule
\multirow{2}{*}{Methods}
& \multicolumn{3}{c}{Performance $\downarrow$}
& \multicolumn{2}{c}{Efficiency $\downarrow$} \\
\cmidrule(lr){2-4}
\cmidrule(lr){5-6}
& Overall & Acc. & Comp. & GPU(G) & Time(s) \\
\midrule
CasMVSNet
& 0.355 & 0.324 & 0.385 & 4.5 & 0.18 \\

UniMVSNet
& 0.315 & 0.352 & 0.278 & 4.8 & 0.27 \\

DMVSNet
& 0.305 & 0.338 & 0.272 & 4.0 & 0.31 \\

TransMVSNet
& 0.305 & 0.321 & 0.289 & 3.7 & 0.70 \\

MVSTER
& 0.313 & 0.350 & 0.276
& \underline{2.7} & \textbf{0.07} \\

GeoMVSNet
& 0.295 & 0.331 & 0.259 & 5.2 & 0.19 \\

ET-MVSNet
& 0.291 & 0.329 & 0.253 & 2.9 & 0.16 \\

MVSFormer
& 0.289 & 0.327 & 0.251 & 3.7 & 0.24 \\

GoMVS
& 0.287 & 0.347 & \underline{0.227}
& 12.1 & 0.64 \\

RRT-MVS
& 0.285 & 0.309 & 0.261
& 3.5 & 0.35 \\

MVSFormer++*
& 0.281 & 0.309 & 0.252
& 4.7 & 0.23 \\

\textit{MonoMVSNet}
& 0.278 & 0.313 & 0.243
& \underline{2.7} & 0.25 \\

MVSMamba
& 0.287 & 0.314 & 0.260
& 2.8 & 0.11 \\

MVSMamba*
& 0.280 & \underline{0.308} & 0.252
& 2.8 & 0.11 \\

CasDiffMVS
& 0.298 & 0.310 & 0.286
& \textbf{1.6} & 0.14 \\

\textit{EC-MVSNet*}
& 0.275 & \textbf{0.297} & 0.253
& 3.5 & 0.26 \\

\textit{SPE-MVS*}
& \underline{0.272} & 0.324 & \textbf{0.220}
& 3.0 & 0.31 \\

\midrule
MVSPro (Ours)
& 0.278 & 0.313 & 0.243
& \underline{2.7} & \underline{0.10} \\

MVSPro* (Ours)
& \textbf{0.270} & 0.320 & \textbf{0.220}
& \underline{2.7} & \underline{0.10} \\
\bottomrule
\end{tabular}
\caption{Quantitative comparison on DTU in terms of performance and efficiency. The best and second-best results are shown in \textbf{bold} and \underline{underlined}, respectively. Methods marked with * are trained on high-resolution images.}
\label{tab:dtu}
\end{table}

\begin{table*}[!t]
\small
\centering
\setlength{\tabcolsep}{1.1mm}
\begin{tabular}{lccccccccccccccccc}
\toprule
\multirow{2}{*}{Methods} &
\multicolumn{7}{c}{Advanced set $\uparrow$} &
\multicolumn{9}{c}{Intermediate set $\uparrow$} \\
\cmidrule(lr){2-8}
\cmidrule(lr){9-17}
& \textbf{Mean} & Aud. & Bal. & Cou. & Mus. & Pal. & Tem.
& \textbf{Mean} & Fam. & Fra. & Hor. & L.H. & M60 & Pan. & P.G. & Tra. \\
\midrule

\multicolumn{17}{c}{\textit{Without Monocular VFM}}\\
\midrule

CasMVSNet
&31.12&19.81&38.46&29.10&43.87&27.36&28.11
&56.84&76.37&58.45&46.26&55.81&56.11&54.06&58.18&49.51\\

TransMVSNet
&37.00&24.84&44.59&34.77&46.49&34.69&36.62
&63.52&80.92&65.83&56.94&62.54&63.06&60.00&60.20&58.67\\

MVSTER
&37.53&26.68&42.14&35.65&49.37&32.16&39.19
&60.92&80.21&63.51&52.30&61.38&61.47&58.16&58.98&51.38\\

UniMVSNet
&38.96&28.33&44.36&39.74&52.89&33.80&34.63
&64.36&81.20&66.43&53.11&63.46&\underline{66.09}&64.84&62.23&57.53\\

WT-MVSNet
&39.91&29.20&44.48&39.55&53.49&34.57&38.15
&65.34&81.87&67.33&57.76&64.77&65.68&64.61&62.35&58.38\\

ET-MVSNet
&40.41&28.86&45.18&38.66&51.10&35.39&43.23
&65.49&81.65&68.79&59.46&65.72&64.22&64.03&61.23&58.79\\

MVSFormer
&40.87&28.22&46.75&39.30&52.88&35.16&42.95
&66.37&82.06&69.34&60.49&68.61&65.67&64.08&61.23&59.53\\

DMVSNet
&41.17&30.08&46.10&40.65&53.53&35.08&41.60
&64.66&81.27&67.54&59.10&63.12&64.64&64.80&59.83&56.97\\

GeoMVSNet
&41.52&30.23&46.54&39.98&53.05&35.98&43.34
&65.89&81.64&67.53&55.78&68.02&65.49&\underline{67.19}&63.27&58.22\\

MVSFormer++
&41.60&29.93&45.69&39.46&53.58&35.56&45.39
&67.18&\textbf{82.69}&69.44&\underline{64.24}
&69.16&64.13&66.43&61.19&60.12\\

GoMVS
&43.07&\textbf{35.52}&47.15&\textbf{42.52}
&52.08&36.34&44.82
&66.44&\underline{82.68}&69.23&\textbf{69.19}
&63.56&65.13&62.10&58.81&\underline{60.80}\\

RRT-MVS
&43.29&30.95&46.42&41.13
&\underline{55.46}&\textbf{37.63}&\textbf{48.12}
&\underline{68.16}&82.54&72.31
&61.44&\textbf{69.89}&65.32&\textbf{68.88}
&64.45&60.48\\

MVSMamba
&\underline{43.32}&30.95&\underline{49.61}&41.04
&54.92&36.72&46.67
&67.67&82.47&\textbf{72.90}
&58.55&\underline{69.63}&65.34&66.88
&\textbf{65.60}&59.98\\

CasDiffMVS
&41.81&\underline{32.66}&45.70&39.34&50.93&35.25&47.01
&65.87&81.74&69.21&63.52&65.89&62.92&62.35&61.31&60.00\\

\textbf{MVSPro (Ours)}
&\textbf{44.01}&31.63&\textbf{50.11}
&\underline{42.04}&\textbf{55.75}&\underline{37.11}
&\underline{47.40}
&\textbf{68.27}&82.07&\underline{72.78}&62.97
&69.27&\textbf{67.26}&65.90
&\underline{64.91}&\textbf{60.98}\\

\midrule
\multicolumn{17}{c}{\textit{With Monocular VFM}}\\
\midrule

MonoMVSNet
&43.58&30.33&46.76&42.90&56.31&37.28&47.88
&68.63&82.38&72.89&62.80&70.49&65.79&68.54&65.54&60.59\\

EC-MVSNet
&44.63&33.30&49.28&41.02&55.90&37.39&50.89
&69.32&82.19&73.20&65.55&69.98&66.44&68.99&66.10&62.07\\

SPE-MVS
&44.72&32.45&49.96&41.75&56.05&37.23&50.89
&69.13&82.85&73.56&64.51&70.33&67.35&65.87&66.14&62.41\\

\bottomrule
\end{tabular}
\caption{Quantitative results on the T\&T benchmark with F-score (\%). The \textbf{mean} refers to the average F-score of all scenes. The best and second-best results are shown in \textbf{bold} and \underline{underlined}, respectively. Methods using monocular VFMs are listed separately and excluded from the ranking for a fair comparison.}
\label{tab:tnt}
% \vspace{-3mm}
\end{table*}

\subsection{Benchmark Evaluation}

\subsubsection{Evaluation on DTU}
We report three standard DTU performance metrics, namely accuracy (Acc.), completeness (Comp.), and their average (Overall), together with two efficiency metrics: GPU memory consumption and running time. For a fair comparison of computational efficiency, all methods are evaluated on the same workstation using 5 input views at a resolution of $832 \times 1152$. Following MVSMamba~\cite{mvsmamba}, MVSPro uses 5-view $832 \times 1152$ images for performance evaluation, whereas MVSPro* uses 5-view $1152 \times 1600$ images. 
% As shown in Tab.~\ref{tab:dtu}, MVSPro* achieves the lowest Overall error and the best average rank across all performance and efficiency metrics, while MVSPro achieves the second-best average rank. 
MVSPro* achieves the best reconstruction performance while maintaining competitive efficiency, and MVSPro also provides a favorable balance between performance and efficiency.
Compared with CasDiffMVS~\cite{diffmvs}, which also incorporates diffusion into MVS, MVSPro achieves a substantially lower Overall error with a shorter running time. Notably, MVSPro* also outperforms the \textit{monocular VFM-based methods}~\cite{monomvsnet, ecmvsnet, spe-mvs}, which rely on large-scale pretrained models. The qualitative results in Fig.~\ref{fig:dtu_ply} further show that the proposed method achieves better reconstruction performance in challenging regions. Additional qualitative comparisons of reconstructed point clouds are provided in the supplementary material.

\subsubsection{Evaluation on T\&T}

\begin{figure}[!t]
  \centering
  \includegraphics[width=\linewidth]{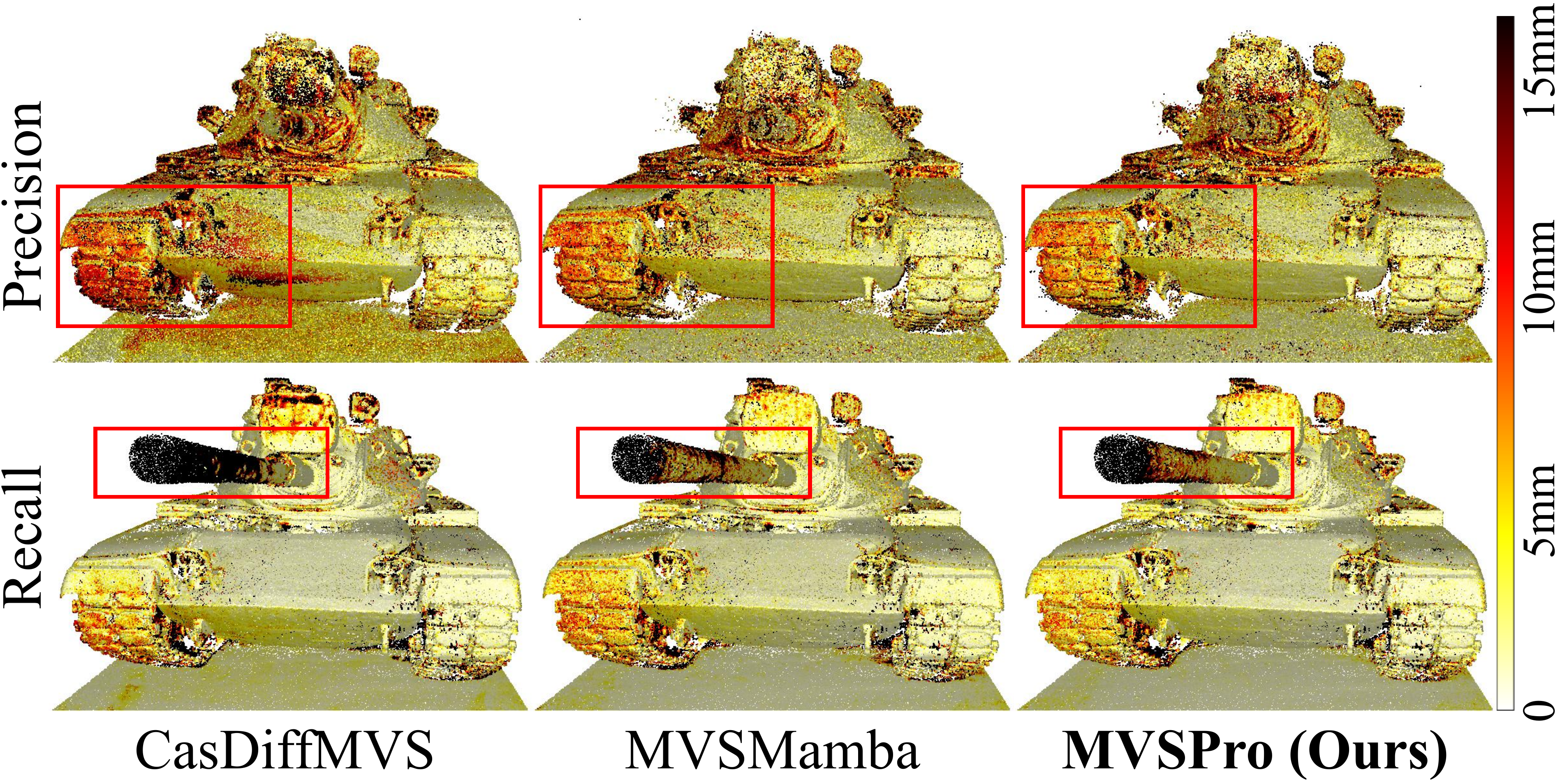}
  \caption{Qualitative comparison of point cloud reconstruction of the M60 scene on the T\&T advanced benchmark.}
  \label{fig:tnt_ply}
  % \vspace{-6mm}
\end{figure}

We evaluate the generalization capability of MVSPro on T\&T using the F-score. Following recent methods~\cite{mvsformer}, we evaluate MVSPro on both the Intermediate and Advanced sets using 21 input view at 2K resolution. As shown in Tab.~\ref{tab:tnt}, among methods without monocular VFMs, MVSPro achieves the highest mean F-score on both the Advanced and Intermediate sets. MVSPro substantially outperforms CasDiffMVS~\cite{diffmvs} on both sets, demonstrating the effectiveness of applying diffusion directly to the probability volume. Methods with monocular VFMs~\cite{monomvsnet, ecmvsnet, spe-mvs} are listed separately because they rely on monocular VFMs pretrained on large-scale datasets. Such pretraining provides strong generalization priors, making direct comparisons with methods trained only on standard MVS datasets less equitable. Nevertheless, MVSPro remains more efficient than these monocular VFM-based methods. Fig.~\ref{fig:tnt_ply} shows the qualitative reconstruction results on the M60 scene, where our method exhibits superior precision and recall.

\subsection{Ablation Study}
To validate the effectiveness of the proposed MVSPro, we conduct comprehensive ablation studies on the DTU evaluation set. We adopt the overall error, accuracy (Acc.), completeness (Comp.), Mean Absolute Error (MAE) during validation stage, GPU memory consumption, and running time as our evaluation metrics. Unless otherwise specified, each variant changes only the specified component while keeping the remaining architecture and training settings unchanged, which is trained using 5-view input images at a resolution of $512 \times 640$ and evaluated with 5-view $832 \times 1152$ images.

\begin{table*}[t]
    \small
    \centering
    % \setlength{\tabcolsep}{0.85mm}
    % \resizebox{\textwidth}{!}{
    \begin{tabular}{l|c|ccc|c|cc}
    \hline
    Experiments & (Identifer) Model Variants & Overall $\downarrow$ & Acc. $\downarrow$ & Comp. $\downarrow$ & MAE $\downarrow$ & GPU (G) $\downarrow$ & Time (s) $\downarrow$ \\
    \hline
    Baseline & (A) Base 3D CNN U-Net Only & 0.294 & 0.302 & 0.286 & 6.05 & 1.7 & 0.089 \\
    \hline
    \multirow{2}{*}{\shortstack[l]{Diffusion \\ Mechanism}} 
    & (B) w./o. Diffusion & 0.284 & 0.315 & 0.253 & 5.40 & 2.7 & 0.103 \\
    & (C) w./o.  Clean Prob. Volume $\mathbf{P}_{s,0}$ & 0.283 & 0.316 & 0.250 & 5.33 & 2.7 & 0.103 \\
    \hline
    \multirow{3}{*}{\shortstack[l]{Diffusion \\ Conditions}} 
    & (D) w./o. Prob. Volume $\mathbf{P}_s$ & 0.285 & 0.316 & 0.254 & 5.31 & 2.5 & 0.103 \\
    & (E) w./o. Depth Map $\mathbf{M}_{\mathbf{P}_s}$ & 0.288 & 0.314 & 0.262 & 5.42 & 2.4 & 0.103 \\
    & (F) w./o. Depth Confidence $\mathbf{C}_{\mathbf{P}_s}$ & 0.283 & 0.314 & 0.254 & 5.39 & 2.4 & 0.103 \\
    \hline
    \multirow{3}{*}{\shortstack[l]{Decoupled \\ Attention}} 
    & (G) w./o. Depth Attention Module (DAM) & 0.284 & 0.316 & 0.252 & 5.41 & 1.9 & 0.102 \\
    & (H) w./o. Spatial Attention Module (SAM)  & 0.288 & 0.308 & 0.268 & 5.53 & 2.6 & 0.097 \\
    & (I) replace SAM with 2D CNN U-Net & 0.285 & 0.316 & 0.254 & 5.42 & 2.6 & 0.098 \\
    \hline
    \textbf{Full Model} & (J) \textbf{MVSPro (Ours)} & 0.278 & 0.313 & 0.243 & 5.28 & 2.7 & 0.103 \\ 
    \hline
    \end{tabular}
    \caption{Ablation study of each component in MVSPro.}
    \label{tab:ablation}
    % \vspace{-2mm}
    % }
\end{table*}

\subsubsection{Effectiveness of Each Component}
As shown in Tab.~\ref{tab:ablation}, experiments (B)--(C), (D)--(F), and (G)--(I) evaluate the diffusion mechanism, conditioning states, and decoupled attention design, respectively. Unless otherwise specified, all variants retain the same conditioning states, DAM, SAM, and cross-entropy supervision using the clean ground-truth probability volume.
% In experiment (B), noisy probability volume $\mathbf{P}_{s,t}$ and time embedding $\mathbf{T}_t$ are removed, while the same conditioning states, DAM, SAM, and clean probability volume supervision are retained. By contrast, the full PVD is trained to reconstruct the clean probability volume from different noisy states. This target-oriented formulation encourages the network to infer the clean probability distribution from the MVS conditions, rather than learning a deterministic transformation tied to a single initial probability volume.
In experiment (B), the diffusion process and timestep embedding $\mathbf{T}_t$ are removed, while the noisy probability volume input $\mathbf{P}_{s,t}$ is replaced with an all-zero tensor of the same shape to keep the network architecture and input dimensions unchanged. The same conditioning states, DAM, SAM, and clean probability volume supervision are retained. By contrast, the full PVD learns to reconstruct the clean probability volume from noisy probability volumes generated at different timesteps, demonstrating the benefit of the diffusion formulation beyond the network architecture itself.
In experiment (C), the clean probability volume $\mathbf{P}_{s,0}$ is replaced with pure Gaussian noise, while the network is still supervised to recover the same clean probability volume using the same loss function. The performance degradation indicates that learning from noisy states constructed at different timesteps is more effective than training only from pure noise.
Experiments (D)--(F) show that the probability volume, depth map, and confidence map provide complementary distributional, geometric, and reliability guidance. Experiments (G)--(I) further validate the decoupled attention design: DAM captures dependencies across depth hypotheses, while SAM models long-range spatial context and performs better than a simple 2D CNN U-Net. Visualization results are provided in the supplementary material.

\begin{table}[!t]
    \centering
    \small
    \setlength{\tabcolsep}{0.85mm}
    \begin{tabular}{lcccc}
    \toprule
    Prediction Target & Overall $\downarrow$ & Acc. $\downarrow$ & Comp. $\downarrow$ & MAE $\downarrow$ \\
    \midrule
    Noise $\boldsymbol{\epsilon}$ & 0.313 & 0.372 & 0.254 & 5.61 \\
    Prob. Residual $\Delta\mathbf{P}_s$ & 0.282 & 0.313 & 0.251 & 5.39 \\
    \textbf{Clean Prob. Volume $\mathbf{P}_{s,0}$} & 0.278 & 0.313 & 0.243 & 5.28 \\
    \bottomrule
    \end{tabular}
    \caption{Effect of diffusion prediction targets.}
    \label{tab:prediction_target}
    % \vspace{-5mm}
\end{table}

\subsubsection{Diffusion Prediction Target}
To justify our prediction target, we compare predicting the injected noise $\boldsymbol{\epsilon}$, the probability residual $\Delta\mathbf{P}_s$, and the clean probability volume $\mathbf{P}_{s,0}$. As shown in Tab.~\ref{tab:prediction_target}, noise prediction with MSE requires the network to fit unstructured random noise rather than directly model the target probability distribution, leading to inferior recovery under strong conditional guidance. 
% Although residual prediction outperforms noise prediction, the residual may contain negative values and thus violates the non-negativity constraint of probability distributions. 
Although residual prediction outperforms noise prediction, the residual does not preserve the bounded and normalized structure of probability distributions, potentially leading to less stable probability predictions.
Directly predicting the clean probability volume preserves its probabilistic structure and achieves the best performance.

\subsubsection{DDIM Sampling Steps}
Tab.~\ref{tab:ddim} shows that additional DDIM sampling steps bring no clear reconstruction gain but increase inference latency. Random timestep sampling during training improves the coverage of different corruption levels, whereas the strong MVS conditions enable direct recovery from the terminal noisy state at inference. A similar observation is reported in CasDiffMVS~\cite{diffmvs}. Accordingly, we adopt one-step DDIM sampling by setting $\Delta t=\tau$.

\begin{table}[t]
    \small
    \centering
    \begin{tabular}{lcccc}
    \toprule
    $\Delta t$ & Overall $\downarrow$ & Acc. $\downarrow$ & Comp. $\downarrow$ & Time(s) $\downarrow$ \\
    \midrule
    $\boldsymbol\tau$ & 0.278 & 0.313 & 0.243 & 0.103 \\
    $\tau / 2$ & 0.278 & 0.313 & 0.243 & 0.129 \\
    $\tau / 5$ & 0.277 & 0.311 & 0.243 & 0.289 \\
    $\tau / 10$ & 0.279 & 0.313 & 0.245 & 0.523 \\
    \bottomrule
    \end{tabular}
    \caption{Ablation study of different DDIM sampling steps.}
    \label{tab:ddim}
\end{table}

\subsubsection{PVD as a Plug-in}
We further integrate PVD into classic four-stage MVSTER~\cite{mvster} and recent SOTA MVSMamba~\cite{mvsmamba} to evaluate its compatibility. As shown in Tab.~\ref{tab:plug-in}, PVD consistently improves their reconstruction performance while retaining competitive efficiency, demonstrating its effectiveness as a lightweight plug-in.

\begin{table}[t]
    \small
    \centering
    \setlength{\tabcolsep}{0.85mm}
    \begin{tabular}{lcccc}
    \toprule
    Methods & Overall $\downarrow$ & MAE $\downarrow$ & GPU(G) $\downarrow$ & Time(s) $\downarrow$  \\
    \midrule
    MVSTER & 0.313 & 6.32 & 2.7 & 0.071 \\
    \textbf{MVSTER+PVD} & 0.307 & 6.07 & 2.7 & 0.079 \\
    MVSMamba & 0.287 & 5.24 & 2.8 & 0.109 \\
    \textbf{MVSMamba+PVD} & 0.279 & 5.14 & 3.0 & 0.120 \\
    \bottomrule
    \end{tabular}
    \caption{Compatibility study of PVD as a plug-in.}
    \label{tab:plug-in}
    % \vspace{-5mm}
\end{table}

\section{Conclusion}

In this paper, we presented MVSPro, an MVS framework equipped with Probability Volume Diffusion (PVD), which performs condition-guided reverse diffusion on probability volumes. The Depth Attention Module (DAM) captures dependencies across depth hypotheses, while the Spatial Attention Module (SAM) models spatial dependencies. Experiments demonstrate that MVSPro achieves state-of-the-art performance on the DTU and Tanks-and-Temples benchmarks while maintaining competitive efficiency.

\section{Acknowledgments}

This work was supported by Beijing Natural Science Foundation (No. 4262058 and No. L257003), and by the Fundamental Research Funds for the Central Universities (No. FRF-TP-25-033).

\bibliography{Reference}

% \clearpage


\end{document}